\documentclass[letterpaper,journal]{IEEEtran}

\usepackage{amsmath,amsfonts,amssymb}
\usepackage{algorithmic}
\usepackage{algorithm}
\usepackage{array}
\usepackage[caption=false,font=normalsize,labelfont=sf,textfont=sf]{subfig}
\usepackage{textcomp}
\usepackage{stfloats}
\usepackage{url}
\usepackage{verbatim}
\usepackage{graphicx}
\usepackage{cite}
\usepackage{booktabs}
\usepackage{multirow}
\usepackage{pifont}
\usepackage{xcolor}
\usepackage{balance}

\begin{document}

\title{ELMA: Event-Based Visual Speaker Verification with Physics-Guided Replay Detection
}

\author{
\IEEEauthorblockN{
Junguang Yao\IEEEauthorrefmark{1},
Peichun Hua,
and Xiaolong Wu\\
}
\IEEEauthorblockA{
The Chinese University of Hong Kong (Shenzhen), Shenzhen, Guangdong 518172, China\\
\IEEEauthorrefmark{1}Corresponding author: junguangyao@link.cuhk.edu.cn
}
}

\maketitle

\begin{abstract}
Lip motion is a behavioral identity cue whose rapid dynamics frame cameras struggle to capture, whereas event cameras sense it at fine temporal resolution and respond to display-induced brightness changes. Despite these advantages, it remains unclear how reliably event-based lip representations support enrollment-based verification under limited enrollment, acquisition changes, and adversarial probes. To address this gap, we propose ELMA, an event-based framework for visual speaker verification. ELMA combines polarity-aware multi-rate temporal encoding, Fast-to-Slow fusion, temporal-slot pooling, and identity-discriminative learning to build speaker embeddings from three enrollment samples. We further introduce EPC-PAD, a training-free, physics-guided presentation attack detection (PAD) method that analyzes ON/OFF phase structure in the original event stream to detect replay, independently of identity matching. Experiments on DVSpeaker evaluate identification and verification across all viewpoint--illumination enrollment--probe combinations, while DVSLip and OuluVS2 assess representation reuse with limited target adaptation. ELMA achieves a mean equal error rate (EER) of 1.11\% under matched conditions and 8.33\% under mismatched conditions. Security evaluation shows that none of 1,500 deepfake probes is accepted under frozen thresholds calibrated on bona fide comparisons. At the EER operating point, 4 of 500 physical-replay probes are accepted, and EPC-PAD rejects all four. The code is available at \url{https://github.com/JiuZeongit/ELMA}.
\end{abstract}


\section{Introduction}
\label{sec:introduction}

\IEEEPARstart{V}{isual} speaker verification checks a claimed identity using the movements of the lips and surrounding tissue during speech. It requires no audio signal or physical contact. Speakers can produce the same word with different lip trajectories~\cite{cetingul2006discriminative,he2024lip}, making articulation a behavioral cue that can complement facial appearance or voice. In practical deployment, a user may enroll with a few recordings under favorable illumination while facing the camera, and later authenticate from a different viewpoint, under degraded illumination, or while uttering different words. The probe might also be another person's utterance, a manipulated video, or a replay of the enrolled user's recording. The practical question is therefore whether those few enrollment recordings support a reliable decision as both the acquisition conditions and the source of the probe change.

Early studies of lip biometrics used shape and color as identity cues~\cite{choras2010lip}. Video-based approaches have since separated articulation from appearance and speech content~\cite{he2024lip}, examined verification with limited enrollment and varying phrases~\cite{koch2024one}, and evaluated matching across datasets, views, and lighting conditions~\cite{luo2026visual}. Recent lip-authentication studies have also examined presentation attacks, including human impersonation, replay, and deepfake manipulation~\cite{he2024lip,koch2024one,chen2025dynamiclip}. In the event domain, facial recordings have supported both lip-reading~\cite{tan2022multi} and face identification~\cite{moreira2022neuromorphic}; replay has also been studied using prompted eye movements~\cite{mastropasqua2026ocular}. For lip-based speaker recognition, NeuroLip introduced DVSpeaker to study transfer from a single training condition to other views and illumination levels~\cite{yao2026neurolip}. Our conference paper~\cite{pricai2026elma} extended this to speakers unseen in training, enrolled with three recordings. These studies show that event-based lip motion can support identity recognition under limited enrollment and changing acquisition conditions. However, their ranking-based results leave open how reliably the same representation can accept or reject a claimed identity. This raises a central question: \emph{How far can an event-based lip identity representation be relied upon once it is turned into an enrollment-based verifier?}

Answering this question involves several related challenges. First, a lip trajectory depends on what is said as well as who says it, while viewpoint and illumination determine what the camera can observe. A profile view, for example, may hide a contour that was visible at enrollment, making identity matching sensitive to acquisition mismatch. Second, a representation learned in one domain may not transfer directly to new speakers, vocabularies, views, or input distributions. When only a few labeled target recordings are available, better matching on the observed word or view does not necessarily extend to words or views absent from the adaptation data. Third, verification places a stronger requirement on the similarity scores than ranking-based identification. The correct speaker can rank first and still fall below the acceptance threshold, while an impostor need only reach that threshold for the claimed identity, regardless of which speaker ranks first. Finally, even a well-calibrated identity score cannot establish how a probe was presented. A replay can preserve the enrolled speaker's actual articulation and therefore resemble the enrollment recordings even when the speaker is absent.

Event cameras provide a useful sensing basis for these challenges because they respond directly to changes in the light reaching each pixel. A frame camera integrates light over an exposure, so fast lip motion may be blurred or missed between frames. An event pixel instead reports the location, time, and polarity of a change once the local log intensity crosses a contrast threshold~\cite{lichtsteiner2008sensor,gallego2022event}. This allows successive lip movements to remain separated in time, while the sensor's wide dynamic range helps preserve motion cues under changing illumination. Event cameras can also capture how a visual signal is presented. During physical replay, changes in the display's light output are recorded together with the depicted lip motion, so periodic display modulation may leave additional traces in the event stream. These properties make event cameras useful for both identity-related motion modeling and replay analysis. However, existing event-based lip studies have mainly focused on recognition or identification, while their use for enrollment-based verification and replay-aware verification remains less explored.

In this paper, we propose ELMA, an event-based framework for enrollment-based visual speaker verification. By exploiting the fine-grained temporal information captured by event cameras, ELMA learns identity representations that support verification from a three-sample enrollment gallery, remain effective across acquisition conditions, and can be adapted with limited target-domain supervision. We further introduce EPC-PAD, a physics-guided replay detector that uses display-induced temporal patterns in the original event stream to complement identity matching. Together, ELMA and EPC-PAD provide identity-level and presentation-level evidence for reliable event-based speaker verification. Our contributions are as follows:
\begin{itemize}
    \item \textbf{An event-based lip verifier with replay protection.} Building on the SlowFast architecture~\cite{feichtenhofer2019slowfast} and our earlier event encoder~\cite{pricai2026elma}, ELMA combines polarity-aware multi-rate event encoding, Fast-to-Slow fusion, learnable temporal-slot pooling, and classification with supervised contrastive learning~\cite{khosla2020supervised} to produce embeddings for three-sample enrollment and cosine-based verification. EPC-PAD further provides a training-free, physics-guided replay check based on ON/OFF phase structure in the event stream. The complete ELMA configuration achieves 88.06\% mean Rank-1 accuracy and 6.06\% mean equal error rate (EER) across the four probe conditions with frontal enrollment.

    \item \textbf{Identification and verification across acquisition conditions.} We evaluate closed-set Rank-1 and open-set verification across all 16 enrollment--probe combinations of viewpoint and illumination on DVSpeaker. Comparisons with ten event-based, temporal-biometric, and appearance-based baselines, together with component-wise ablations, show how ELMA behaves under matched and mismatched acquisition conditions. Across the full condition matrix, mean EER increases from 1.11\% for matched conditions to 8.33\% for mismatched conditions, while ELMA retains 70.50\% Rank-1 accuracy for the challenging frontal-to-$90^\circ$ setting.

    \item \textbf{Representation reuse with limited target data.} We study enrollment-only transfer and limited target adaptation on DVSLip~\cite{tan2022multi} and OuluVS2~\cite{anina2015ouluvs2}. DVSLip examines reuse across new speakers and speaking content, while OuluVS2 tests larger viewpoint and input-domain shifts. On DVSLip, unseen-word Rank-1 reaches 96.98\% with 20 adaptation words per identity, whereas OuluVS2 shows that transfer remains difficult under the largest viewpoint changes.

    \item \textbf{Adversarial evaluation and replay protection.} With the encoder, enrollment embeddings, and identity thresholds (calibrated on bona fide comparisons) frozen, we evaluate zero-effort impersonation, three deepfake pipelines, and physical replay. We further evaluate EPC-PAD alone and jointly with ELMA, quantifying replay rejection, genuine-acceptance cost, and sensitivity to the PAD threshold. None of the 1,500 deepfake probes is accepted, while EPC-PAD removes all four replay acceptances observed among 500 probes at $\tau_{\mathrm{EER}}$, with genuine TAR decreasing from 99.6\% to 94.4\% on the jointly evaluated subset.
\end{itemize}

\textbf{Relation to our conference paper.} A preliminary version~\cite{pricai2026elma} introduced the event-based SlowFast encoder, trained with cross-entropy only, for closed-set identification of unseen speakers from three enrollment recordings on DVSpeaker. This paper adds supervised contrastive learning and temporal-slot pooling; open-set verification across all enrollment--probe condition pairs; transfer experiments on DVSLip and OuluVS2; a security evaluation against zero-effort, deepfake, and replay attacks; and the EPC-PAD replay detector.

The remainder of this paper is organized as follows.
Section~II reviews related work on biometric identity recognition and verification, event-based biometric identity modeling, and biometric presentation attacks and defenses.
Section~III presents the proposed ELMA framework and the EPC-PAD replay protection module.
Section~IV describes the experimental protocols and evaluates cross-condition matching, representation reuse, adversarial robustness, and replay protection.
Finally, Section~V concludes the paper and discusses future research directions.

\section{Related Work}
\label{sec:relatedworks}

\subsection{Biometric Identity Recognition and Verification}

Biometric identification ranks enrolled candidates, whereas verification determines whether an observation supports a claimed identity~\cite{jain2004biometric}. Both tasks rely on learning discriminative identity representations. Whether based on appearance (such as facial features) or behavior (such as gait, speech, and gesture), these representations should not only rank the correct identity highly but also distinguish genuine from impostor comparisons. 

As one of the most widely studied and deployed biometric technologies, face recognition typically learns discriminative embeddings through metric learning or angular margins~\cite{schroff2015facenet,deng2019arcface}, while subsequent approaches improve robustness to feature quality, alignment, and template aggregation~\cite{meng2021magface,kim2022adaface,saadabadi2024aroface,kim2022cluster}. 

Behavioral biometrics instead exploit individual movement patterns. GaitSet aggregates gait observations without preserving temporal order~\cite{chao2019gaitset}, whereas GaitPart models short-term dynamics~\cite{fan2020gaitpart}. Gesture-based authentication methods such as SCUT-DHGA and TS2N further explore motion representations and temporal aggregation~\cite{liu2021dynamic,lin2023random}. These studies highlight the importance of how behavioral sequences are represented and summarized for identity matching.

Speaker-related biometrics can combine acoustic and visual information through attention or multimodal fusion~\cite{shon2019noise,qian2021audiovisual,praveen2023audio}. Lip biometrics offer an alternative that relies on visible articulation without audio. Early methods use lip geometry and texture~\cite{choras2010lip,lai2014sparse}, while subsequent studies investigate physiological and motion-based identity cues~\cite{cetingul2006discriminative,wang2012physiological}. TDVSA and Luo et al. examine appearance, articulation, and linguistic content for authentication~\cite{he2024lip,luo2026visual}. WhisperNetV2 and DynamicLip further emphasize temporal dynamics in lip-based identity modeling~\cite{zakeri2024whispernetv2,chen2025dynamiclip}.

Beyond these considerations, practical verification also requires limited enrollment and robustness to acquisition changes. Few-sample and single-recording enrollment have been studied for lip authentication~\cite{hu2023lippassword,koch2024one}, while cross-condition evaluation and limited-data adaptation address variations in acquisition and target domains~\cite{chen2025dynamiclip,luo2026visual,nanduri2024semisupervised}. A practical system should therefore support both reliable identity matching from a few enrollment samples and adaptation to new distributions when limited target data are available. Accordingly, we evaluate verification under acquisition changes and separately examine representation reuse on DVSLip~\cite{tan2022multi} and OuluVS2~\cite{anina2015ouluvs2}.

\subsection{Event-Based Biometric Identity Modeling}

Event cameras asynchronously record local brightness changes with spatial coordinates, timestamps, and polarities~\cite{lichtsteiner2008sensor,gallego2022event}. Their fine temporal resolution supports motion analysis, but extracting useful identity information requires suitable event representations. Time-surface methods such as HOTS and HATS aggregate local event history~\cite{lagorce2017hots,sironi2018hats}, while space-time event clouds preserve event coordinates and timing~\cite{wang2019space}. Event frames and voxel grids provide regular inputs for convolutional networks, including differentiable event representations~\cite{gallego2022event,gehrig2019end}. These approaches balance temporal detail against computational regularity.

Temporal modeling further determines how event information is integrated. Event-driven gesture recognition demonstrates asynchronous processing~\cite{amir2017low}, while Event Transformer+ combines active-region tokens with temporal memory~\cite{sabater2023event}. Multi-rate processing was introduced by SlowFast networks~\cite{feichtenhofer2019slowfast} to separate slow semantic and fast motion pathways. Event-based lip reading uses multiscale spatiotemporal features~\cite{tan2022multi}. However, preserving fine temporal activity and aggregating an entire recording into an identity descriptor remain distinct challenges.

Event-based identity recognition has been explored in gait, face, and person re-identification. EV-Gait and EGST model gait using event features and graph-based temporal representations~\cite{wang2019evgait,chen2024egst}. Moreira et al. investigate identity information in neuromorphic facial recordings~\cite{moreira2022neuromorphic}, while SFE-Net and CMTC explore complementary representations for event-based person re-identification~\cite{tan2026spectrum,li2025event}. These methods establish the potential of event sensing for identity discrimination.

Closer to our setting, NeuroLip introduces DVSpeaker for cross-scene event-based speaker recognition~\cite{yao2026neurolip}. Our preceding PRICAI work extends this setting to unseen identities, three-sample enrollment, and multi-condition closed-set identification~\cite{pricai2026elma}. Building on this foundation, ELMA incorporates temporal-slot pooling and identity-discriminative learning, and extends evaluation to open-set verification, limited-data representation reuse, and adversarial probes. 

\subsection{Biometric Presentation Attacks and Defenses}
Biometric verification systems face several security threats, including zero-effort impersonation, deepfake attacks, and physical replay~\cite{jain2004biometric,bustard2014targeted}. These threats have motivated extensive research into defenses for biometric authentication systems.

Zero-effort impersonation uses another person's unmodified sample under a false identity claim. In lip-based biometrics, articulation depends on spoken content as well as speaker identity~\cite{cetingul2006discriminative,he2024lip}, allowing attackers to further exploit content-matched utterances in targeted mimicry attacks. Learning discriminative identity representations can help distinguish genuine users from impostors and reduce the risk of false acceptance, including under content-matched attacks.

Deepfake generation introduces additional threats to visual authentication~\cite{mirsky2021creation}. Deepfake techniques can manipulate facial appearance or motion to imitate a target identity. FOMM transfers motion using learned keypoints~\cite{siarohin2019first}, FaceFusion with HyperSwap performs identity swapping~\cite{facefusion,facefusion_hyperswap}, and Face2Face enables facial reenactment~\cite{thies2016face2face}. To address such threats, digital forgery detection has been widely investigated. FaceForensics++ provides a benchmark for evaluating manipulation detection~\cite{rossler2019faceforensics}, while Face X-Ray examines blending boundaries~\cite{li2020facexray}, and LipForensics identifies inconsistencies in mouth dynamics~\cite{haliassos2021lips}.

Physical replay presents a previously recorded sample to the capture sensor, constituting a presentation attack under ISO/IEC 30107-1~\cite{iso30107framework}. Presentation attack detection (PAD) addresses such threats by examining evidence of how an observation was acquired. Active approaches require challenge responses, including eye movements, illumination responses, or prompted content~\cite{sluganovic2018reflexive,tang2018faceflashing,he2024lip,luo2026visual}. Passive methods instead exploit physiological or recapture cues, such as depth, pulse, motion blur, and local intensity variations~\cite{liu2018auxiliary,li2019replayed,yu2020searching}. However, robustness under changing acquisition conditions and unseen attacks remains challenging, as investigated through OULU-NPU, domain-generalization methods, and anti-spoofing surveys~\cite{boulkenafet2017oulu,jia2020singleside,yu2023survey}. Related lip-authentication studies have also evaluated replay attacks~\cite{he2024lip,chen2025dynamiclip}.

Interestingly, event cameras offer additional evidence through the temporal structure of display recapture. Mastropasqua et al. investigate event-based liveness detection using ocular dynamics~\cite{mastropasqua2026ocular}. In contrast, our EPC-PAD analyzes relative ON/OFF phase and temporal phase consistency to identify replay-related patterns in the original event stream. It operates independently of ELMA's identity encoder and requires no additional training. Combining their decisions enables joint evaluation of identity acceptance, replay rejection, and genuine-user acceptance cost.

\section{Method}
\label{sec:method}

\begin{figure*}[t]
    \centering
    \includegraphics[width=0.8\textwidth]{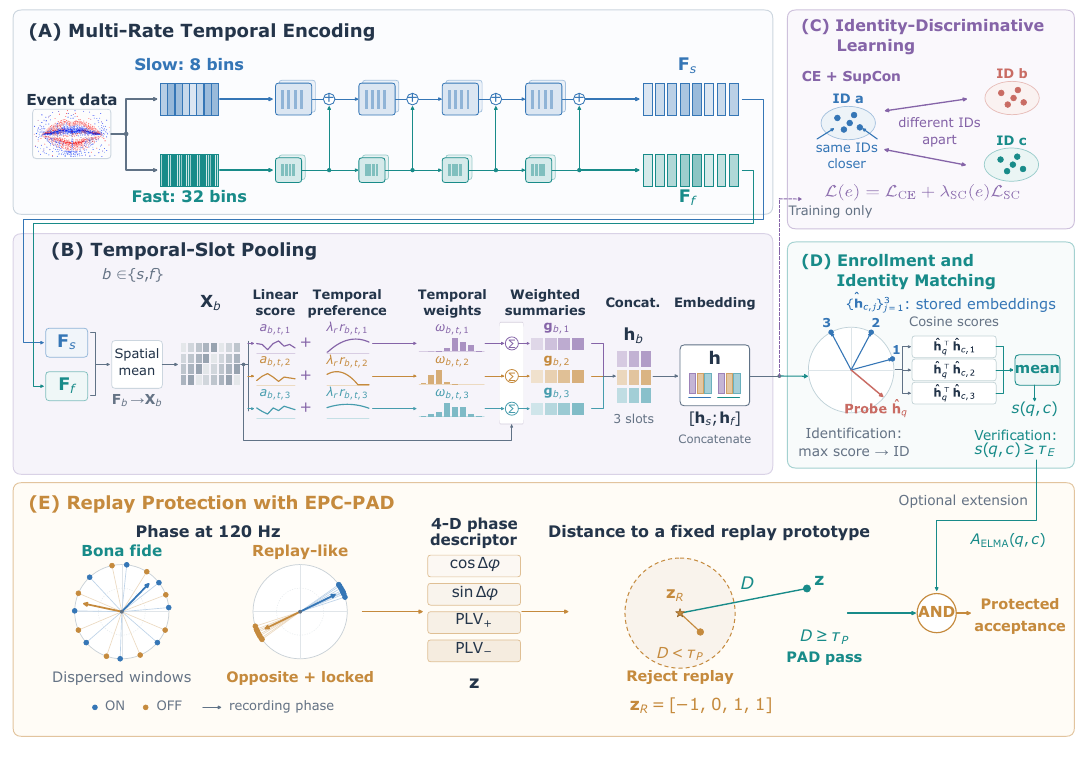}
    \caption{Overview of ELMA and its optional EPC-PAD extension. A shared encoder maps enrollment and probe recordings to identity embeddings through multi-rate temporal encoding and three-slot temporal pooling. Classification and supervised contrastive objectives train the encoder, while inference uses mean cosine similarity to three enrollment embeddings. EPC-PAD independently measures replay-oriented phase regularity; the AND rule applies only to the replay-protected configuration.}
    \label{fig:overview}
\end{figure*}

ELMA learns speaker identity embeddings from event-based lip motion for enrollment-based closed-set identification and open-set verification. Its design connects three questions: how to represent motion at different temporal resolutions, how to retain multiple temporal summaries in a fixed-length embedding, and how to train that embedding for identity matching. As shown in Fig.~\ref{fig:overview}, the model comprises five components:
\begin{enumerate}
    \item \textbf{Multi-rate temporal encoding} constructs Slow and Fast count volumes from the same event recording. The two branches process different temporal resolutions, with Fast-to-Slow fusion integrating their features at successive depths.
    \item \textbf{Temporal-slot pooling} learns three weighted temporal summaries for each branch. Each summary combines feature content with a learnable temporal preference, allowing different parts of the recording to contribute separately to the identity embedding.
    \item \textbf{Identity-discriminative learning} combines classification supervision with supervised contrastive learning. The latter directly constrains the embedding similarities used for enrollment-based identification and verification.
    \item \textbf{Enrollment and identity matching} stores multiple embeddings for each enrolled identity and compares a probe with the corresponding enrollment embeddings using mean cosine similarity.
    \item \textbf{Replay protection with EPC-PAD} optionally examines phase regularity in the original event recording to detect physical replay. It operates independently of ELMA training and supplements the verification decision only when replay protection is enabled.
\end{enumerate}
The specific design of each component is detailed below. 

\subsection{Multi-Rate Temporal Encoding}
\label{subsec:problem}
\label{subsec:representation}
\label{subsec:slowfast}

Temporal discretization determines which changes remain distinguishable in an event representation. Coarse bins aggregate activity over longer intervals, whereas fine bins separate shorter changes. Following the multi-rate principle of SlowFast~\cite{feichtenhofer2019slowfast} and our event-based encoder~\cite{pricai2026elma}, ELMA uses a wider Slow branch and a narrower Fast branch. Both branches receive polarity-aware event counts, and their distinction lies in temporal resolution rather than input modality.

Let $\mathcal{E}=\{e_n=(x_n,y_n,t_n,p_n)\}_{n=1}^{N_e}$ denote the input events within a region of width $W$ and height $H$. Here, $(x_n,y_n)$ are coordinates relative to the input region, $t_n$ is elapsed time from the start of the recording, and polarity $p_n$ indicates a brightness increase (positive) or decrease (negative). For branch $b\in\{s,f\}$, we divide the recording into $T_b$ temporal bins. With $t_*=\max_n t_n$, event $n$ is assigned to
\begin{equation}
    \tau_n^{(b)}
    =\min\!\left\{T_b-1,
    \left\lfloor\frac{t_n}{t_*}T_b\right\rfloor\right\}.
    \label{eq:event_bin}
\end{equation}
Positive and negative events are accumulated in separate channels. Writing $\chi_n=\mathbb{I}[p_n>0]$, where $\mathbb{I}[\cdot]$ is the indicator function, the input volume is
\begin{equation}
    \begin{aligned}
    V_b(\chi,\tau,y,x)
    =\log\!\Bigl(1+\sum_{n=1}^{N_e}
    &\mathbb{I}[\chi_n=\chi,\;\tau_n^{(b)}=\tau]\\
    {}\cdot{}&\mathbb{I}[x_n=x,\;y_n=y]\Bigr).
    \end{aligned}
    \label{eq:event_volume}
\end{equation}
The logarithm compresses large event counts while preserving zero entries and count ordering. These values form $\mathbf{V}_b\in\mathbb{R}^{2\times T_b\times H\times W}$, with $W=200$ and $H=160$. We use $T_f=32$ and $T_s=T_f/\alpha=8$, where $\alpha=4$. The two volumes are constructed independently from the same events, giving coarse and fine temporal descriptions of the same recording.

Each branch contains a 3-D convolutional stem and three residual stages, with two blocks per stage. The Slow branch uses channel widths $(32,64,128,256)$ after the stem and successive stages, while the Fast branch uses $(16,32,64,128)$. The Slow branch maintains eight temporal steps; the corresponding Fast lengths are $(32,32,16,8)$. This allocates more channels to the coarse representation while retaining finer temporal sampling in the early Fast features.

Fast features enter the Slow branch after the stem and each residual stage. Let $\mathcal{S}_b$ denote a branch stem and $\mathcal{R}_b^{(\ell)}$ its $\ell$th residual stage. We write $\mathbf{F}_b^{(\ell)}$ for the features before fusion and $\widetilde{\mathbf{F}}_s^{(\ell)}$ for the updated Slow features. The stem and residual stages compute
\begin{equation}
    \begin{aligned}
    \mathbf{F}_b^{(0)}&=\mathcal{S}_b(\mathbf{V}_b),
        \qquad b\in\{s,f\},\\
    \mathbf{F}_s^{(\ell)}&=\mathcal{R}_s^{(\ell)}
        (\widetilde{\mathbf{F}}_s^{(\ell-1)}),\\
    \mathbf{F}_f^{(\ell)}&=\mathcal{R}_f^{(\ell)}
        (\mathbf{F}_f^{(\ell-1)}),
        \qquad \ell=1,2,3.
    \end{aligned}
    \label{eq:branch_encoding}
\end{equation}
At each depth $\ell\in\{0,1,2,3\}$, adaptive temporal average pooling $\Pi_T$ aligns the Fast features to the Slow temporal length. A $1\times1\times1$ convolution with batch normalization, denoted by $\phi_\ell$, matches the channel dimensions before addition:
\begin{equation}
    \widetilde{\mathbf{F}}_s^{(\ell)}
    =\operatorname{ReLU}\!\left(
    \mathbf{F}_s^{(\ell)}
    +\phi_\ell\!\left(\Pi_T(\mathbf{F}_f^{(\ell)})\right)
    \right).
    \label{eq:fusion}
\end{equation}
This direction allows the Slow branch to accumulate Fast-derived updates while the Fast branch maintains its own feature sequence. Addition integrates the aligned features without increasing the Slow channel width. The final outputs are $\mathbf{F}_s=\widetilde{\mathbf{F}}_s^{(3)}$ and $\mathbf{F}_f=\mathbf{F}_f^{(3)}$, with $C_s=256$ and $C_f=128$ channels. Both have $T=8$ temporal steps and spatial dimensions $H'=10$ and $W'=13$.

\subsection{Temporal-Slot Pooling}
\label{subsec:slotpool}

The encoder produces a sequence of features for each branch. Uniform temporal averaging would merge their contributions into one summary, leaving no explicit separation between different portions of the recording. Temporal-slot pooling instead forms three weighted summaries. A \emph{slot} is a learnable temporal weighting function: it combines a preference for feature content with a preferred location and extent within the recording. The resulting summaries remain separate in the final embedding. We use three slots to preserve multiple complementary temporal summaries rather than collapsing the entire sequence into a single representation. This provides enough capacity to capture distinct temporal patterns across the recording while keeping the pooled representation compact; the slots are learned jointly and are not assigned predefined articulation stages.

For branch $b$, we first average the final feature map $\mathbf{F}_b\in\mathbb{R}^{C_b\times T\times H'\times W'}$ over space while retaining the temporal axis:
\begin{equation}
    \mathbf{x}_{b,t}
    =\frac{1}{H'W'}\sum_{y=1}^{H'}\sum_{x=1}^{W'}
    (\mathbf{F}_b)_{:,t,y,x},
    \qquad \mathbf{x}_{b,t}\in\mathbb{R}^{C_b}.
    \label{eq:spatial_pooling}
\end{equation}
The sequence $\mathbf{X}_b=[\mathbf{x}_{b,1},\ldots,\mathbf{x}_{b,T}]^\top$ therefore contains one feature vector per temporal step. For slot $k\in\{1,2,3\}$, a linear score measures the contribution of each feature, and a quadratic temporal preference favors positions near a learned center:
\begin{equation}
    \begin{aligned}
    a_{b,t,k}&=\mathbf{w}_{b,k}^\top\mathbf{x}_{b,t}+\beta_{b,k},\\
    r_{b,t,k}&=-\frac{1}{2}
        \left(\frac{u_t-\mu_{b,k}}{\sigma_{b,k}}\right)^2,
        \qquad u_t=\frac{t-1}{T-1}.
    \end{aligned}
    \label{eq:slot_scores}
\end{equation}
Here, $\mathbf{w}_{b,k}$ and $\beta_{b,k}$ are learned scoring parameters. The normalized coordinate $u_t$ locates each step within the recording; the learned center $\mu_{b,k}\in(0,1)$ and width $\sigma_{b,k}>0$ determine the location and spread of the temporal preference. A larger width makes this preference less concentrated. Each branch learns its own parameters.

The two scores jointly determine a slot's temporal weights:
\begin{equation}
    \omega_{b,t,k}
    =\frac{\exp(a_{b,t,k}+\lambda_r r_{b,t,k})}
    {\sum_{t'=1}^{T}\exp(a_{b,t',k}+\lambda_r r_{b,t',k})},
    \qquad \lambda_r=2.
    \label{eq:slot_weights}
\end{equation}
The content term varies with the input recording, whereas the learned temporal preference provides a common positional reference across recordings. Normalization is performed over time independently for each slot. Slots may overlap and are not assigned fixed articulation labels or a prescribed temporal order.

Each slot then produces a weighted temporal summary:
\begin{equation}
    \mathbf{g}_{b,k}
    =\sum_{t=1}^{T}\omega_{b,t,k}\mathbf{x}_{b,t},
    \qquad \mathbf{g}_{b,k}\in\mathbb{R}^{C_b}.
    \label{eq:slot_summary}
\end{equation}
We concatenate the three summaries within each branch and then combine the two branches:
\begin{equation}
    \begin{aligned}
    \mathbf{h}_b&=[\mathbf{g}_{b,1};\mathbf{g}_{b,2};\mathbf{g}_{b,3}],\\
    \mathbf{h}&=[\mathbf{h}_s;\mathbf{h}_f],
    \end{aligned}
    \label{eq:identity_embedding}
\end{equation}
where $[\,;\,]$ denotes vector concatenation. The Slow and Fast summaries have dimensions 768 and 384, respectively, giving an identity embedding $\mathbf{h}\in\mathbb{R}^{1152}$. Identity learning receives the individual temporal summaries from both branches, not another average across slots.

\subsection{Identity-Discriminative Learning}
\label{subsec:training}

We train the embedding with two forms of identity supervision. Cross-entropy associates each recording with its training identity, while supervised contrastive learning directly supervises cosine similarities between recordings. The latter connects representation learning to the similarity measure used during verification.

For sample $i$ with identity label $c_i$, a linear classifier maps the unnormalized embedding to logits $\mathbf{o}_i=\mathbf{W}_{\mathrm{cls}}\mathbf{h}_i+\mathbf{b}_{\mathrm{cls}}$. With $C_{\mathrm{id}}$ training identities, label smoothing distributes part of the target probability uniformly across the classes:
\begin{equation}
    q_{ic}=(1-\epsilon_{\mathrm{LS}})\mathbb{I}[c=c_i]
    +\frac{\epsilon_{\mathrm{LS}}}{C_{\mathrm{id}}},
    \qquad \epsilon_{\mathrm{LS}}=0.1.
    \label{eq:smoothed_target}
\end{equation}
The classification loss over minibatch $\mathcal{B}$ is
\begin{equation}
    \mathcal{L}_{\mathrm{CE}}
    =-\frac{1}{|\mathcal{B}|}
    \sum_{i\in\mathcal{B}}\sum_{c=1}^{C_{\mathrm{id}}}
    q_{ic}\log\frac{\exp(o_{ic})}
    {\sum_{d=1}^{C_{\mathrm{id}}}\exp(o_{id})}.
    \label{eq:identity_ce}
\end{equation}

For contrastive learning, we normalize the same embedding as $\hat{\mathbf{h}}_i=\mathbf{h}_i/\|\mathbf{h}_i\|_2$, so its inner product with another normalized embedding equals cosine similarity. Training batches include pairs of recordings from the same identity, preferentially drawn from different acquisition conditions when available. Let $P(i)=\{j\in\mathcal{B}:j\neq i,\ c_j=c_i\}$ be the same-identity partners of sample $i$, and let $\mathcal{I}$ contain the samples with at least one such partner. The supervised contrastive loss is
\begin{equation}
    \begin{aligned}
    \mathcal{L}_{\mathrm{SC}}
    ={}&-\frac{1}{|\mathcal{I}|}
    \sum_{i\in\mathcal{I}}\frac{1}{|P(i)|}
    \sum_{j\in P(i)}\\
    &\quad\log
    \frac{\exp(\hat{\mathbf{h}}_i^\top\hat{\mathbf{h}}_j/\tau_c)}
    {\sum_{a\in\mathcal{B}\setminus\{i\}}
    \exp(\hat{\mathbf{h}}_i^\top\hat{\mathbf{h}}_a/\tau_c)},
    \end{aligned}
    \label{eq:identity_sc}
\end{equation}
where $\tau_c=0.07$ controls the scale of the similarity scores. Each same-identity partner is a positive; all other-identity samples are negatives, and the denominator includes every sample except $i$ itself. This objective encourages higher similarity to the positive recordings relative to the other batch members. It acts directly on the normalized identity embedding, with no additional projection head.

The combined objective is
\begin{equation}
    \mathcal{L}(e)=\mathcal{L}_{\mathrm{CE}}
    +\lambda_{\mathrm{SC}}(e)\mathcal{L}_{\mathrm{SC}},
    \label{eq:identity_loss}
\end{equation}
where $e$ denotes the epoch. Classification alone is used in epochs 1--3. The contrastive weight then takes values $0.025$, $0.05$, $0.075$, and $0.1$ in epochs 4--7 and remains $0.1$ thereafter. Training uses the designated training identities. A single checkpoint is selected based on the highest mean closed-set Rank-1 and used for both identification and verification.

\subsection{Enrollment and Identity Matching}
\label{subsec:matching}

Enrollment and probe recordings use the same ELMA encoder and normalized embedding. To enroll identity $c$, we store three embeddings $\{\hat{\mathbf{h}}_{c,j}\}_{j=1}^{3}$ without updating the encoder. A probe $q$ is compared with all three enrollment recordings using mean cosine similarity:
\begin{equation}
    s(q,c)=\frac{1}{3}\sum_{j=1}^{3}
    \hat{\mathbf{h}}_q^\top\hat{\mathbf{h}}_{c,j}.
    \label{eq:identity_score}
\end{equation}
The training classifier is not used for inference. Closed-set identification assigns the identity with the largest score, $\arg\max_c s(q,c)$. For verification, the decision for a claimed identity is
\begin{equation}
    A_{\mathrm{ELMA}}(q,c)
    =\mathbb{I}[s(q,c)\geq\tau_E],
    \label{eq:elma_decision}
\end{equation}
where $\tau_E$ is the identity acceptance threshold. For open-set verification, genuine and impostor comparison scores are evaluated over a range of similarity thresholds. In the security evaluation, this threshold is calibrated using bona fide genuine and impostor comparisons, then frozen together with the encoder and enrollment embeddings.

\subsection{Replay Protection with EPC-PAD}
\label{subsec:threat}
\label{subsec:epcpad}

Identity matching measures agreement with an enrolled speaker; physical replay detection additionally checks how the event recording was produced. A display can impose periodic brightness changes on the presented motion. Since ON (positive) and OFF (negative) events respond to opposite signs of brightness change, such modulation may produce recurring responses with approximately opposite phase. EPC-PAD describes this structure by the relative ON/OFF phase and the persistence of each polarity's phase over time. It operates independently on the original event recording and uses a fixed prototype, without joint training with ELMA. We use $f_0=120$~Hz to test whether the 120-Hz replay display introduces a consistent phase pattern into the event stream. EPC-PAD does not classify replay based on 120-Hz energy alone, but on the relative ON/OFF phase and the temporal phase consistency of both polarities.

We accumulate ON and OFF events into count signals $s_+[n]$ and $s_-[n]$ on a common 1-ms grid, with sampling rate $F_s=1000$~Hz and the earliest event as the time origin. For polarity $\rho\in\{+,-\}$, the full-recording Fourier coefficient at $f_0$ is
\begin{equation}
    Z_\rho=\sum_{n=0}^{N_t-1}(s_\rho[n]-\bar{s}_\rho)
    \exp\!\left(-\mathrm{j}2\pi f_0 n/F_s\right),
    \label{eq:pad_recording_coefficient}
\end{equation}
where $N_t$ is the number of time bins, $\bar{s}_\rho$ is the signal mean, and $\mathrm{j}^2=-1$. The relative phase is
\begin{equation}
    \Delta\varphi=\arg(Z_+Z_-^*),
    \label{eq:pad_relative_phase}
\end{equation}
where $^*$ denotes complex conjugation and $\arg$ extracts the phase angle. This quantity measures the phase offset between the two polarities over the complete recording.

To measure whether the phase persists over time, we also use complete 500-ms windows with a 250-ms stride. For a window beginning at bin $a_m$, with $L=500$ bins and local mean $\bar{s}_{\rho,m}$, we compute
\begin{equation}
    C_{\rho,m}=\sum_{r=0}^{L-1}
    (s_\rho[a_m+r]-\bar{s}_{\rho,m})
    \exp\!\left(-\mathrm{j}2\pi f_0(a_m+r)/F_s\right).
    \label{eq:pad_window_coefficient}
\end{equation}
Using $a_m+r$ places all window phases on the same recording-level time reference. For each polarity, we retain windows whose coefficient magnitude is at least the amplitude floor:
\begin{equation}
    \begin{aligned}
    \eta_\rho&=\max\!\left\{
        0.1\,\operatorname{median}_m|C_{\rho,m}|,\epsilon_A\right\},\\
    \mathcal{V}_\rho&=\{m:|C_{\rho,m}|\geq\eta_\rho\},
    \end{aligned}
    \label{eq:pad_valid_windows}
\end{equation}
where $\epsilon_A>0$ is a small numerical floor. The phase-locking value averages the unit phase vectors of the retained windows:
\begin{equation}
    \mathrm{PLV}_\rho
    =\left|\frac{1}{|\mathcal{V}_\rho|}
    \sum_{m\in\mathcal{V}_\rho}\exp\!\left(\mathrm{j}\arg C_{\rho,m}\right)\right|.
    \label{eq:plv}
\end{equation}
A value near one indicates consistent phase across windows; differing phases reduce the average magnitude. At least three complete windows are required, and $\mathrm{PLV}_\rho$ is set to zero if fewer than three pass the amplitude criterion.

Based on the observed replay pattern in Sec.~\ref{subsec:epcpad_eval}, we use both the relative phase between ON/OFF streams and the temporal phase consistency within each polarity. EPC-PAD therefore represents each recording with four features: the cosine and sine of the recording-level ON/OFF phase difference, followed by the positive and negative PLVs,
\begin{equation}
    \mathbf{z}=[\cos(\Delta\varphi),\ \sin(\Delta\varphi),
    \mathrm{PLV}_+,\ \mathrm{PLV}_-],
    \label{eq:pad_feature}
\end{equation}
where $\Delta\varphi$ is the full-recording phase difference. The sine and cosine avoid a discontinuity at $\pm\pi$. Since replay exhibits nearly opposite ON/OFF phase and strong phase locking, we define the replay prototype as $\mathbf{z}_{R}=[-1,\,0,\,1,\,1].$
The replay score is the Euclidean distance to this prototype:
\begin{equation}
    D(\mathbf{z})=\|\mathbf{z}-\mathbf{z}_R\|_2.
    \label{eq:pad_distance}
\end{equation}
A smaller distance indicates closer agreement with the targeted replay phase structure. The threshold $\tau_P$ is independently calibrated as the empirical first percentile of bona fide distances from identities disjoint from the PAD evaluation identities, then frozen. A probe is rejected as replay when $D(\mathbf{z})<\tau_P$ and passes the PAD test when $D(\mathbf{z})\geq\tau_P$.

Only in the replay-protected configuration do we combine this test with the ELMA verification decision:
\begin{equation}
    A_{\mathrm{protected}}(q,c)
    =A_{\mathrm{ELMA}}(q,c)
    \land\mathbb{I}[D(\mathbf{z}_q)\geq\tau_P].
    \label{eq:joint}
\end{equation}
This additional test leaves the learned identity representation, enrollment embeddings, and identity threshold unchanged.
\section{Experimental Evaluation}
\label{sec:experiments}

We evaluate ELMA on identification and verification across acquisition conditions, compare it with ten baselines, ablate its components, test representation reuse on two further datasets, and attack the frozen model with zero-effort, deepfake, and replay probes before evaluating EPC-PAD.

\subsection{Datasets, Protocols, and Implementation}
\label{subsec:exp_setup}

\textbf{DVSpeaker.} The main experiments use DVSpeaker, introduced in NeuroLip~\cite{yao2026neurolip}. It contains 50 identities articulating ten digits, with mouth-event samples represented at $200\times160$ pixels. The four acquisition conditions are SI-$0^\circ$, SI-$45^\circ$, SI-$90^\circ$, and II-$0^\circ$, where SI and II denote sufficient and insufficient illumination, respectively, and the angle ($0^\circ$, $45^\circ$, $90^\circ$) denotes the camera viewpoint. Each identity contributes 100 samples per condition.

\textbf{Identification and verification.} The standard DVSpeaker protocol uses three enrollment samples per identity. The identity score is the mean cosine similarity between the normalized probe embedding and the enrollment embeddings. Closed-set identification assigns each probe to the highest-scoring identity among identities 31--50. For open-set verification, identities 31--40 are enrolled as known subjects, and identities 41--50 serve as unknown subjects. The enrollment partition is fixed across methods. Under SI-$0^\circ$, verification yields 970 genuine and 18,730 impostor comparison scores. The security evaluation uses the separate calibration and test protocol specified in Sec.~\ref{subsec:security_eval}.

\textbf{Evaluation metrics.} Rank-1 accuracy measures the fraction of correctly identified probes; Known R1 (Rank-1) restricts this measure to probes from enrolled known identities. False acceptance rate (FAR) and true acceptance rate (TAR) are the fractions of impostor and genuine comparisons accepted, respectively. Equal error rate (EER) is the error rate where false acceptance and false rejection are equal or closest. We also report TAR at FAR=1\% and FAR=0.1\%. Attack success rate (ASR) measures the fraction of attack trials accepted as the claimed identity. For presentation-attack detection, attack presentation classification error rate (APCER) measures replay attacks classified as bona fide, and bona fide presentation classification error rate (BPCER) measures bona fide samples classified as attacks. Average classification error rate (ACER) is their arithmetic mean.

\textbf{Implementation.} ELMA is implemented in PyTorch and trained on one NVIDIA RTX 4090 GPU. The Fast stream uses 32 temporal bins and $\alpha=4$ (eight Slow bins); the complete model uses additive Fast-to-Slow fusion and three temporal slots per branch, with 10.343M parameters. Training runs for up to 50 epochs with AdamW (learning rate $1\times10^{-3}$ cosine-annealed to $1\times10^{-5}$, weight decay $1\times10^{-4}$) and a condition-aware P--K sampler ($P=16$, $K=2$) that pairs samples of the same identity from different acquisition conditions when available. Loss settings follow Sec.~\ref{subsec:training}. The dataset is split by identity into training (IDs 1--24), validation (IDs 25--30), and testing (IDs 31--50). Closed-set and open-set training use the same architecture but select checkpoints based on the highest mean validation Rank-1 across four probe conditions and the lowest validation EER, respectively. Either selected checkpoint can be evaluated on both closed-set identification and open-set verification using the held-out test identities, without further training. Target adaptation (Sec.~\ref{subsec:cross_dataset}) runs for at most 200 epochs, with checkpoints selected by target-domain validation accuracy.

\subsection{Enrollment--Probe Condition Mismatch}
\label{subsec:condition_generalization}

A complete $4\times4$ enrollment--probe matrix evaluates each condition as both an enrollment source and a probe domain. For identification, all 20 evaluation identities are enrolled with three samples from one condition and tested under all four conditions. For verification, identities 31--40 are known subjects and identities 41--50 are unknown. The fixed three-sample grouping is reused across all sixteen combinations.

\begin{figure}[!t]
    \centering
    \includegraphics[width=0.8\columnwidth]{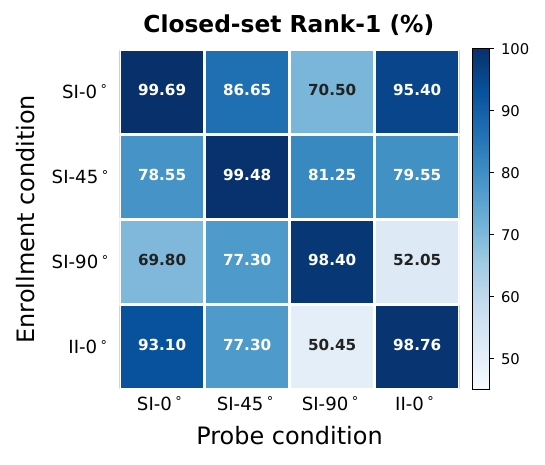}\par
    \vspace{1mm}
    {\small (a) Closed-set Rank-1 accuracy.}\par
    \vspace{2mm}
    \includegraphics[width=0.8\columnwidth]{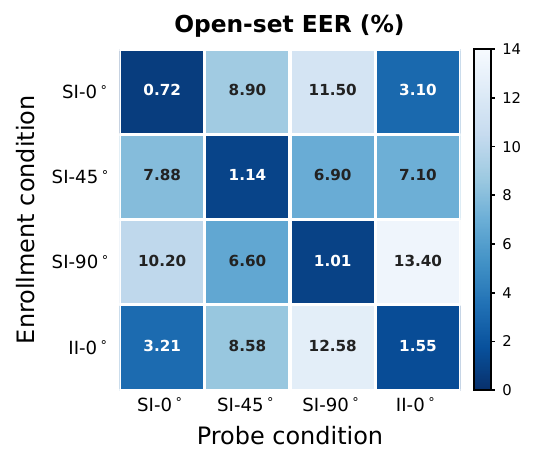}\par
    \vspace{1mm}
    {\small (b) Open-set EER.}\par
    \caption{Cross-condition matching on DVSpeaker. Rows denote enrollment conditions and columns denote probe conditions. SI and II denote sufficient and insufficient illumination; the angle is the camera viewpoint. All values are percentages.}
    \label{fig:cross_condition}
\end{figure}

Matched conditions provide a strong reference in Fig.~\ref{fig:cross_condition}: mean Rank-1 is 99.08\% and mean EER is 1.11\%. The SI-$90^\circ$ condition alone reaches 98.40\% Rank-1 when both enrollment and probes use the side view. Across mismatched conditions, mean Rank-1 falls to 75.99\% and mean EER rises to 8.33\%.

The type of mismatch matters. A change in frontal illumination retains 95.40\% Rank-1 for SI-$0^\circ\!\rightarrow$II-$0^\circ$ and 93.10\% in the reverse direction. Combining illumination mismatch with the largest viewpoint change reduces Rank-1 to 50.45\% for II-$0^\circ\!\rightarrow$SI-$90^\circ$ and 52.05\% in the reverse direction, with EERs of 12.58\% and 13.40\%, respectively. Because a side-view recording is recognizable when used for both enrollment and probes, the difficulty lies in matching across views, not in the side view itself. Results also depend on direction, so enrollment and probe conditions are not interchangeable.

\subsection{Comparison with Existing Methods}
\label{subsec:comparison}

We compare ELMA with three groups of methods: event-based models (Event Transformer+, SFE-Net, CMTC, and PRICAI'26), temporal biometric models (TS2N, TDVSA, and SCUT-DHGA), and appearance-based models (AdaFace, ARoFace, and CAFace). All methods use the same evaluation identities and three-sample enrollment partition. PRICAI'26~\cite{pricai2026elma} is our preceding SlowFast-based framework and serves as a direct baseline for evaluating the improvements introduced by ELMA. Enrollment is fixed to SI-$0^\circ$, with identification evaluated under all four probe conditions and verification under SI-$0^\circ$ probes.

We adapt the input interfaces to DVSpeaker while retaining the main architectural designs and experiment setups. Among the event-based models, Event Transformer+ uses native event tokens with its official small configuration, SFE-Net uses 33.3-ms event voxels with three-window aggregation, and CMTC uses 90 event frames with segmental temporal sampling. For temporal biometric models, TS2N uses 20 uniformly accumulated event frames, TDVSA uses 50 frames and adjacent-frame optical flow, and SCUT-DHGA uses its single-modal I3D authentication stream with 90 frames. The appearance-based models receive an image accumulated over the full recording: AdaFace uses Improved ResNet-101, ARoFace adds its training-time adversarial warp to the same input configuration, and CAFace adds a 512-dimensional gallery aggregator. Each method's final identity descriptor supplies normalized similarity scores for identification and verification.

\begin{table*}[!t]
\centering
\caption{Comparison with existing methods on DVSpeaker (SI-$0^\circ$ enrollment).}
\label{tab:main_comparison}
\small
\setlength{\tabcolsep}{3.2pt}
\renewcommand{\arraystretch}{1.15}
\begin{tabular*}{\textwidth}{@{\extracolsep{\fill}}l ccccc c cc c c@{}}
\toprule
\multirow{2}{*}{Method} &
\multicolumn{5}{c}{Closed-set Rank-1 (\%) $\uparrow$} &
\multirow{2}{*}{EER (\%) $\downarrow$} &
\multicolumn{2}{c}{TAR (\%) $\uparrow$} &
\multirow{2}{*}{Known R1 (\%) $\uparrow$} &
\multirow{2}{*}{Params} \\
\cmidrule(lr){2-6}
\cmidrule(lr){8-9}
& SI-$0^\circ$ & SI-$45^\circ$ & SI-$90^\circ$ & II-$0^\circ$ & Mean
& & FAR=1\% & FAR=0.1\% & & \\
\midrule

\multicolumn{11}{l}{\textit{Event-based models}} \\
Event Transformer+~\cite{sabater2023event}
& 46.39 & 32.95 & 15.35 & 30.30 & 31.25
& 15.65 & 29.28 & 8.66 & 69.18 & 0.662M \\

SFE-Net~\cite{tan2026spectrum}
& 89.28 & 44.10 & 21.75 & 57.70 & 53.21
& 5.77 & 73.61 & 49.59 & 94.12 & 276.100M \\

CMTC~\cite{li2025event}
& 90.46 & 44.15 & 29.75 & 70.15 & 58.63
& 3.51 & 86.60 & 47.63 & 98.14 & 39.225M \\

PRICAI'26~\cite{pricai2026elma}
& 99.18 & \underline{74.95} & \underline{50.20}
& \underline{87.25} & \underline{77.90}
& 1.26 & \underline{98.56} & \underline{89.90}
& 98.97 & 10.319M \\

\addlinespace[2pt]
\multicolumn{11}{l}{\textit{Temporal biometric models}} \\
TS2N~\cite{lin2023random}
& 96.13 & 39.75 & 30.80 & 83.10 & 62.45
& \underline{1.14} & 98.14 & 75.57 & 98.66 & 34.680M \\

TDVSA~\cite{he2024lip}
& 74.90 & 30.45 & 25.45 & 44.20 & 43.75
& 6.49 & 63.40 & 34.74 & 88.35 & 63.116M \\

SCUT-DHGA~\cite{liu2021dynamic}
& \underline{99.43} & 50.45 & 34.55 & 81.20 & 66.41
& 1.44 & 97.32 & 87.73 & \underline{99.59} & 4.453M \\

\addlinespace[2pt]
\multicolumn{11}{l}{\textit{Appearance-based face recognition models}} \\
AdaFace~\cite{kim2022adaface}
& 97.89 & 44.25 & 22.90 & 75.70 & 60.18
& 2.38 & 93.81 & 82.89 & \underline{99.59} & 65.166M \\

ARoFace~\cite{saadabadi2024aroface}
& 96.80 & 54.15 & 28.20 & 83.80 & 65.74
& 1.87 & 93.71 & 67.11 & 99.07 & 65.166M \\

CAFace~\cite{kim2022cluster}
& 98.56 & 48.10 & 23.35 & 79.80 & 62.45
& 2.26 & 95.67 & 86.08 & \underline{99.59} & 65.937M \\

\midrule
\textbf{ELMA (Ours)}
& \textbf{99.69} & \textbf{86.65} & \textbf{70.50}
& \textbf{95.40} & \textbf{88.06}
& \textbf{0.72} & \textbf{99.48} & \textbf{95.67}
& \textbf{99.90} & 10.343M \\
\bottomrule
\end{tabular*}

\par\vspace{3pt}
\parbox{\textwidth}{\footnotesize\raggedright
Verification uses SI-$0^\circ$ probes.
Bold and underlined values indicate the best and second-best results, respectively.
}
\end{table*}

Table~\ref{tab:main_comparison} shows that several methods saturate under matched frontal conditions: SCUT-DHGA reaches 99.43\% Rank-1 against ELMA's 99.69\%. The gap opens under viewpoint mismatch, where ELMA reaches 86.65\% on SI-$45^\circ$ and 70.50\% on SI-$90^\circ$, exceeding PRICAI'26, the strongest competing method in both conditions, by 11.70 and 20.30 percentage points, respectively. Its four-condition mean is 88.06\%, compared with 77.90\% for PRICAI'26, an improvement of 10.16 percentage points.

The baseline groups degrade in different ways. Appearance-based models (AdaFace, ARoFace, and CAFace) are strong on frontal probes but drop at larger angles, consistent with the sensitivity of accumulated-image representations to the visible mouth geometry. Temporal biometric models vary widely: SCUT-DHGA has the best baseline mean Rank-1, whereas TDVSA reaches 43.75\%. Among event-based models, PRICAI'26 achieves the strongest baseline cross-scene performance. ELMA further improves upon PRICAI'26 with only 0.024M additional parameters, suggesting the additional benefits of temporal-slot pooling and identity-discriminative learning.

Verification on matched frontal probes also favors ELMA. It lowers EER from the best baseline's 1.14\% to 0.72\% and reaches 99.48\% TAR at FAR=1\% and 95.67\% at FAR=0.1\% (best baseline: 89.90\% from PRICAI'26). With 10.343M parameters, ELMA has nearly the same model size as PRICAI'26 (10.319M), while achieving substantially better cross-scene identification.

\subsection{Ablation Study}
\label{subsec:ablation}

We examine temporal resolution, Fast-to-Slow fusion, pooling, and identity supervision using the same partition and SI-$0^\circ$ enrollment. A0 is a Slow-only reference with global average pooling (GAP) and CE. A1 and A2 use temporal-slot pooling and CE+SC with only the Slow or Fast branch, respectively. A3 retains both branches without Fast-to-Slow fusion; A4 replaces temporal-slot pooling with GAP; A5 removes SC; and A6 replaces additive fusion with concatenation. A7 is the complete model. Rank-1 is evaluated with all 20 evaluation identities (IDs~31--50) enrolled using three SI-$0^\circ$ samples per identity, while EER is evaluated with IDs~31--40 as enrolled identities and IDs~41--50 as unknown identities. In both cases, probes are drawn separately from SI-$0^\circ$, SI-$45^\circ$, SI-$90^\circ$, and II-$0^\circ$.

\begin{table*}[!t]
\centering
\caption{Ablation of ELMA components (SI-$0^\circ$ enrollment).}
\label{tab:elma_complete_ablation}
\small
\setlength{\tabcolsep}{2.8pt}
\renewcommand{\arraystretch}{1.15}
\begin{tabular*}{\textwidth}{@{\extracolsep{\fill}}c cc cc c ccccc ccccc@{}}
\toprule
\multirow{2}{*}{Variant} &
\multicolumn{2}{c}{Temporal Branch} &
\multicolumn{2}{c}{Aggregation} &
\multirow{2}{*}{Loss} &
\multicolumn{5}{c}{Rank-1 (\%) $\uparrow$} &
\multicolumn{5}{c}{EER (\%) $\downarrow$} \\
\cmidrule(lr){2-3}
\cmidrule(lr){4-5}
\cmidrule(lr){7-11}
\cmidrule(lr){12-16}
& Slow & Fast & Fusion & Pool & &
SI-$0^\circ$ & SI-$45^\circ$ & SI-$90^\circ$ & II-$0^\circ$ & Mean &
SI-$0^\circ$ & SI-$45^\circ$ & SI-$90^\circ$ & II-$0^\circ$ & Mean \\
\midrule
A0 & $\checkmark$ & -- & None & GAP & CE
& \textbf{99.74} & 76.55 & 40.80 & 94.65 & 77.94
& 2.27 & 11.90 & 24.38 & 3.99 & 10.64 \\

A1 & $\checkmark$ & -- & None & TSP & CE+SC
& 98.71 & 86.25 & 59.60 & 95.75 & 85.08
& 1.83 & \underline{7.60} & \underline{12.40} & 2.90 & 6.18 \\

A2 & -- & $\checkmark$ & None & TSP & CE+SC
& 97.94 & 81.60 & 46.85 & 95.55 & 80.48
& 1.96 & \underline{7.60} & 16.30 & 3.09 & 7.24 \\

A3 & $\checkmark$ & $\checkmark$ & None & TSP & CE+SC
& 98.71 & 79.75 & 51.10 & \textbf{96.55} & 81.53
& 2.45 & 8.60 & 14.09 & \textbf{2.70} & 6.96 \\

A4 & $\checkmark$ & $\checkmark$ & Add & GAP & CE+SC
& 98.76 & \textbf{92.25} & \underline{61.25} & \underline{95.80} & \underline{87.02}
& 1.34 & \textbf{5.70} & 13.71 & 3.52 & \underline{6.07} \\

A5 & $\checkmark$ & $\checkmark$ & Add & TSP & CE
& 98.87 & 79.20 & 60.35 & 90.95 & 82.34
& \underline{0.92} & 12.59 & 18.90 & \underline{2.80} & 8.80 \\

A6 & $\checkmark$ & $\checkmark$ & Concat & TSP & CE+SC
& 97.58 & 73.35 & 45.35 & 89.75 & 76.51
& 4.03 & 10.00 & 17.58 & 6.00 & 9.40 \\
\midrule
\textbf{A7} & $\checkmark$ & $\checkmark$ & Add & TSP & CE+SC
& \underline{99.69} & \underline{86.65} & \textbf{70.50} & 95.40 & \textbf{88.06}
& \textbf{0.72} & 8.90 & \textbf{11.50} & 3.10 & \textbf{6.06} \\
\bottomrule
\end{tabular*}
\par\vspace{3pt}
\parbox{\textwidth}{\footnotesize\raggedright
TSP: temporal-slot pooling; SC: supervised contrastive loss. Bold and underlined values indicate the best and second-best results at the reported precision.
}
\end{table*}

A0 has the highest SI-$0^\circ$ Rank-1 in Table~\ref{tab:elma_complete_ablation}, 99.74\%, but reaches only 40.80\% on SI-$90^\circ$. With temporal-slot pooling and SC fixed, the Slow-only A1 has a higher mean Rank-1 than the Fast-only A2 (85.08\% versus 80.48\%), and retaining both streams without fusion in A3 gives 81.53\%, below A1. Simply combining the two branches is therefore insufficient; they also need Fast-to-Slow fusion.

The form of fusion matters more. Relative to A3, additive fusion in A7 raises mean Rank-1 to 88.06\% and lowers mean EER from 6.96\% to 6.06\%. Replacing addition with concatenation in A6 reduces mean Rank-1 by 11.55 percentage points and raises mean EER by 3.34 points. Under this architecture and training protocol, additive fusion works better than either no fusion or the evaluated concatenation variant.

Pooling matters mainly under large view shifts. Compared with GAP in A4, temporal-slot pooling raises SI-$90^\circ$ Rank-1 from 61.25\% to 70.50\%, consistent with a benefit from retaining separate temporal summaries under the largest view shift. A4 is better on SI-$45^\circ$, with 92.25\% Rank-1 and 5.70\% EER against 86.65\% and 8.90\% for A7, and the mean EERs are nearly identical (6.07\% and 6.06\%). The pooling design is thus supported by the highest mean Rank-1 and the large-view gain, not by a uniform advantage over GAP.

Removing SC in A5 lowers mean Rank-1 from 88.06\% to 82.34\% and raises mean EER from 6.06\% to 8.80\%, supporting direct supervision of embedding similarities in addition to identity classification. Taken together, A7 has the highest mean Rank-1 and the strongest SI-$90^\circ$ result, while A4 is better on SI-$45^\circ$ and A5 on II-$0^\circ$ EER.

\subsection{Cross-Dataset Generalization}
\label{subsec:cross_dataset}

On DVSLip, a short adaptation vocabulary carries over to unseen words: unseen-word Rank-1 reaches 96.98\% with 20 adaptation words per identity. On OuluVS2, transfer degrades quickly as the viewpoint moves away from the adapted views.

We test transfer to new identities and input domains, first by reusing the encoder as is and then with increasing target supervision. DVSLip contains 40 speakers, 100 English words, and five repetitions per word; it changes the speakers, acquisition domain, and linguistic content while retaining the event modality. OuluVS2 contains 52 speakers recorded from synchronized cameras, with digit and phrase subsets evaluated over five views. Its frame-derived inputs additionally test reuse across representations and viewpoints.

We consider three transfer settings. \emph{Enrollment-only transfer} reuses the DVSpeaker-trained encoder to construct a target-domain gallery without updating the model. \emph{Minimal target adaptation} adds a small amount of target-domain supervision with separate validation samples. \emph{Progressive adaptation} expands the supervision through broader vocabulary coverage on DVSLip and broader viewpoint coverage on OuluVS2.

\paragraph{DVSLip}
The fixed-word experiment asks whether enrollment with limited spoken content supports recognition of other words. One randomly drawn word, ``tomorrow'', is held fixed across identities and regimes. Enrollment-only transfer uses two samples of this word per identity, forming an 80-sample gallery, and evaluates same-word and all-word probes. Minimal adaptation uses one training sample and one independent validation sample per identity (40 samples each) and retains the checkpoint with the highest validation accuracy within 200 epochs.

\begin{table}[t]
\centering
\caption{Fixed-word transfer to DVSLip (Rank-1, \%).}
\label{tab:dvslip_fixed}
\small
\setlength{\tabcolsep}{5.0pt}
\renewcommand{\arraystretch}{1.08}
\begin{tabular}{@{}lrr@{}}
\toprule
Setting & Same-word & All-word \\
\midrule
Enrollment only & 60.83 & 44.75 \\
1-sample adaptation & \textbf{77.50} & \textbf{56.60} \\
\bottomrule
\end{tabular}
\end{table}

Table~\ref{tab:dvslip_fixed} shows that the unchanged encoder already recognizes the new speakers, with 60.83\% Rank-1 on same-word probes and 44.75\% across all words. One-sample adaptation raises these values to 77.50\% and 56.60\%. The improvement extends beyond the enrollment word, although the same-word advantage persists.

We then expand the adaptation vocabulary with a separate random-word protocol. For each of $K$ sampled words, every identity contributes one training sample and one independent validation sample, so $K$ counts \emph{training samples per identity}. Because this construction is independent of the fixed-word experiment, its $K=1$ result does not repeat the one-sample result above.

\begin{figure}[!t]
    \centering
    \includegraphics[width=0.8\columnwidth]{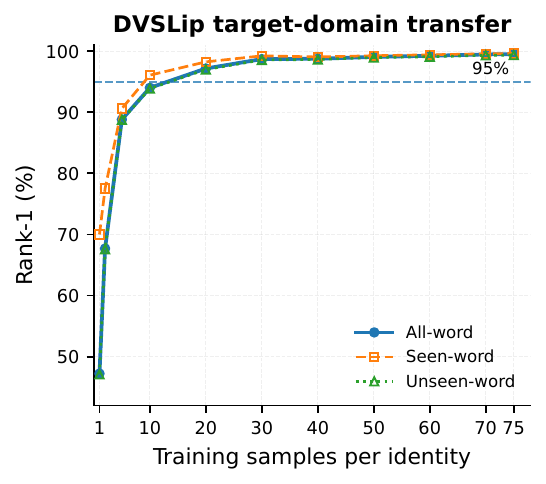}
    \caption{Progressive adaptation on DVSLip under the separate random-word protocol. Rank-1 accuracy is reported for seen, unseen, and all words. The budget counts training samples per identity and excludes validation samples. The dashed line marks 95\% Rank-1 accuracy.}
    \label{fig:dvslip_transfer}
\end{figure}

\emph{Seen words} are the words included in the adaptation vocabulary, \emph{unseen words} are the remaining words, and \emph{all words} is the complete vocabulary. Figure~\ref{fig:dvslip_transfer} shows rapid gains at small budgets: all-word Rank-1 rises from 47.25\% at $K=1$ to 88.80\% at $K=5$ and reaches 97.14\% at $K=20$, where unseen-word accuracy is 96.98\%. At $K=1$, seen-word accuracy is already 70.00\%, against 47.12\% for unseen words. Further supervision flattens the curves (99.50\% at $K=75$), and the seen and unseen curves nearly coincide.

The 96.98\% unseen-word accuracy at $K=20$ suggests that users need not provide examples covering the full vocabulary, since a limited adaptation vocabulary already generalizes to unseen content. The all-word curve tracks the unseen-word curve at small budgets because unseen words dominate there. Both the number of training samples and the vocabulary coverage grow with $K$, so the trend reflects their combined effect.

\paragraph{OuluVS2}
For OuluVS2, we build a two-channel input from the mouth-video frames: the grayscale intensity frame $I_t$ and the signed inter-frame difference $D_t=I_t-I_{t-1}$, mapped by $(D_t+1)/2$ and clipped to $[0,1]$ to match the intensity range. This preserves appearance and short-term motion without an event simulator, and tests whether the DVSpeaker-trained encoder transfers to a frame-derived input rather than an asynchronous event stream.

Enrollment-only transfer uses a three-sample gallery from View~1 and the unchanged DVSpeaker encoder. The fixed minimal-adaptation protocol randomly selects two View~1 training samples and one independent validation sample per identity, giving 104 training and 52 validation samples. These samples are removed from the corresponding evaluation pool. The best validation checkpoint within 200 epochs is evaluated on Views~1--5 for digits and phrases, testing both adaptation to the target domain and transfer beyond the adaptation view.

\begin{table}[t]
\centering
\caption{Fixed-protocol transfer to OuluVS2 (Rank-1, \%). Enroll.: enrollment only; Adapt.: View~1 adaptation.}
\label{tab:oulu_transfer}
\small
\setlength{\tabcolsep}{5.0pt}
\renewcommand{\arraystretch}{1.08}
\begin{tabular}{@{}lrrrr@{}}
\toprule
& \multicolumn{2}{c}{Digits} & \multicolumn{2}{c}{Phrases} \\
\cmidrule(lr){2-3}\cmidrule(lr){4-5}
View & Enroll. & Adapt. & Enroll. & Adapt. \\
\midrule
1 & 91.23 & \textbf{96.86} & 85.83 & \textbf{95.01} \\
2 & 43.62 & \textbf{63.89} & 35.64 & \textbf{58.59} \\
3 & 21.17 & \textbf{27.13} & 20.64 & \textbf{26.67} \\
4 & 10.39 & \textbf{12.12} & 12.82 & \textbf{12.95} \\
5 & 3.78 & \textbf{5.77} & \textbf{6.28} & 3.72 \\
\midrule
Mean & 34.04 & \textbf{41.16} & 32.24 & \textbf{39.39} \\
\bottomrule
\end{tabular}
\end{table}

Enrollment-only recognition is strong on View~1 but declines markedly at other views (Table~\ref{tab:oulu_transfer}). Minimal adaptation raises the five-view mean from 34.04\% to 41.16\% for digits and from 32.24\% to 39.39\% for phrases, with the largest gain on View~2. Views~4 and 5 remain difficult, and phrase accuracy on View~5 even decreases from 6.28\% to 3.72\%. A View~1 update thus improves the average but not every view.

The progressive experiment uses a separate fixed-content view-coverage construction. Adaptation expands from View~1 to Views~1--4, with each selected view contributing two training samples and one independent validation sample per identity. Only views absent from adaptation are evaluated; View~5 is excluded because including it would leave no unseen view. Because the gallery and probe compositions differ from the fixed minimal-adaptation protocol, the View~1 results in Tables~\ref{tab:oulu_transfer} and~\ref{tab:oulu_scaling} are interpreted within their respective splits.

\begin{table}[t]
\centering
\caption{Progressive view adaptation on OuluVS2 (Rank-1, \%). V1--$j$: adaptation on Views~1 through $j$; ``--'': view used for adaptation, not tested.}
\label{tab:oulu_scaling}
\small
\setlength{\tabcolsep}{3.5pt}
\renewcommand{\arraystretch}{1.08}
\begin{tabular}{@{}llrrrr@{}}
\toprule
\multirow{2}{*}{Subset} & \multirow{2}{*}{Test} &
\multicolumn{4}{c}{Adaptation views} \\
\cmidrule(lr){3-6}
& & V1 & V1--2 & V1--3 & V1--4 \\
\midrule
\multirow{4}{*}{Digits}
& View 2 & 60.90 & -- & -- & -- \\
& View 3 & 27.56 & 69.87 & -- & -- \\
& View 4 & 13.46 & 20.51 & 59.62 & -- \\
& View 5 & 8.97 & 6.41 & 4.49 & 21.79 \\
\midrule
\multirow{4}{*}{Phrases}
& View 2 & 62.82 & -- & -- & -- \\
& View 3 & 22.44 & 66.67 & -- & -- \\
& View 4 & 9.62 & 27.56 & 63.46 & -- \\
& View 5 & 1.92 & 1.28 & 3.85 & 14.74 \\
\bottomrule
\end{tabular}
\end{table}

Table~\ref{tab:oulu_scaling} shows that gains are largest when adaptation includes views closer to the held-out view. For digits, View~3 improves from 27.56\% with View~1 adaptation to 69.87\% with Views~1--2, and View~4 from 13.46\% to 59.62\% with Views~1--3; phrases follow the same pattern. The most distant view is the exception: digit accuracy on View~5 first falls from 8.97\% to 6.41\% and 4.49\% and rises to 21.79\% only after View~4 is added, and phrase accuracy is also non-monotonic, reaching 14.74\% with Views~1--4. More supervision therefore does not ensure gains on every unseen view when adaptation remains geometrically distant from the test condition. Large viewpoint changes are likewise the hardest case in the DVSpeaker condition matrix.

\subsection{Security Evaluation}
\label{subsec:security_eval}

We evaluate security at fixed operating points of the frozen DVSpeaker-trained encoder and enrollment templates, varying the probe from natural recordings of other speakers to synthesized videos and physical replays. All security experiments use SI-$0^\circ$. In brief, zero-effort impersonation is the most successful attack (4.27\% ASR at $\tau_{\mathrm{EER}}$), no deepfake probe is accepted, and four of 500 replay probes are accepted.

We first calibrate two verification thresholds on bona fide samples so that all attacks are assessed at the same operating points. For each identity and digit, the bona fide samples are divided into enrollment, calibration, and held-out test subsets in a 3:2:5 split. The three enrollment samples are fixed for each of the 20 evaluation identities. The 400 calibration probes each produce one genuine and 19 impostor comparisons, giving 400 genuine and 7,600 impostor scores. These scores determine $\tau_{\mathrm{EER}}=0.832385$ at the EER operating point and $\tau_{\mathrm{FAR1}}=0.844126$ at the FAR=1\% operating point, which then stay fixed for all bona fide and attack evaluations. On the independent bona fide test set (1,000 genuine and 19,000 impostor scores), the corresponding TARs are 96.1\% and 93.2\%, respectively.

ASR uncertainty is estimated with a cluster-level nonparametric percentile bootstrap ($B=2000$ resamples). Each resample draws clusters with replacement and recomputes ASR from their pooled successes and trial counts; the 2.5th and 97.5th percentiles give the 95\% interval. Clusters are source identities for zero-effort impersonation and victim identities for replay, which preserves the dependence among trials from the same identity.

\paragraph{Zero-effort impersonation}
We evaluate whether natural recordings from other speakers can be accepted as a target identity, considering matched-content probes, unmatched-content probes, and the combined all-digit setting. The 20 evaluation identities, IDs~31--50, form ten two-identity target groups, $(31,32), (33,34), \ldots, (49,50)$. Each group is assigned one target digit, with three enrollment samples of that digit for each target identity. For a given group, its own two identities are excluded from the source pool, and each of the remaining 18 identities provides five held-out samples for each digit.

For the matched-content condition, only samples of the target digit are used, giving $18\times5=90$ trials per group and 900 trials overall. The unmatched-content condition uses the other nine digits, giving $18\times9\times5=810$ trials per group and 8,100 trials overall. Together they form the all-digit zero-effort setting with 9,000 trials. The split tests whether matching the spoken content to the target enrollment affects attack success. Confidence intervals use 20 source-identity clusters, including for the matched-content subset.

\begin{table}[!t]
\centering
\caption{Zero-effort impersonation against frozen ELMA.}
\label{tab:zero_effort_attack}
\small
\setlength{\tabcolsep}{1.5pt}
\renewcommand{\arraystretch}{1.15}
\begin{tabular*}{\columnwidth}{@{\extracolsep{\fill}}l r r r r r@{}}
\toprule
\multirow{2}{*}{Content} &
\multirow{2}{*}{$n$} &
\multirow{2}{*}{\shortstack{Mean\\score}} &
\multicolumn{2}{c}{$\tau_{\mathrm{EER}}$} &
$\tau_{\mathrm{FAR1}}$ \\
\cmidrule(lr){4-5}
\cmidrule(l){6-6}
& & & ASR & 95\% CI & ASR \\
\midrule
Matched-content
& 900 & 0.6537 & 4.44\% & 2.11--6.78\% & 3.33\% \\

Unmatched-content
& 8100 & 0.6476 & 4.25\% & 2.12--6.74\% & 3.01\% \\

All-digit
& 9000 & 0.6482 & 4.27\% & 2.19--6.71\% & 3.04\% \\
\bottomrule
\end{tabular*}
\par\vspace{3pt}
\parbox{\columnwidth}{\footnotesize\raggedright
CIs use source-identity-level percentile bootstrap ($B=2000$, seed 20261010).
}
\end{table}

The all-digit zero-effort setting achieves ASRs of 4.27\% and 3.04\% at $\tau_{\mathrm{EER}}$ and $\tau_{\mathrm{FAR1}}$, respectively (Table~\ref{tab:zero_effort_attack}). The matched-content condition gives 4.44\% (40/900) and 3.33\% (30/900), with 95\% CIs of 2.11--6.78\% and 1.44--5.33\%. These rates are close to those of unmatched content (4.25\% and 3.01\%), indicating that attack success is not strongly affected by whether the spoken digit matches the target enrollment content.

Attack success also varies substantially across target groups. Group~7 (IDs~45--46) reaches 12.33\% ASR at $\tau_{\mathrm{EER}}$ and 10.33\% at $\tau_{\mathrm{FAR1}}$, whereas several groups remain close to zero. All zero-effort probes are natural event recordings captured through the same sensing process as legitimate inputs.

\paragraph{Deepfake attacks}
In the deepfake setting, an attacker attempts to impersonate an enrolled victim using manipulated facial video. For example, the attacker may use a victim photo and a recording of their own target-content speech to generate a probe with the victim's appearance for presentation to ELMA. We select three representative deepfake methods: FOMM~\cite{siarohin2019first} transfers motion from a driving sequence to a source appearance; FaceFusion~\cite{facefusion,facefusion_hyperswap} substitutes identity appearance through face swapping; and Face2Face~\cite{thies2016face2face} transfers facial motion through reenactment. These pipelines test three distinct forms of video manipulation under the same verification rule.
The generated RGB videos are converted into event-domain probes using v2e~\cite{hu2021v2e}. Each video is cropped to the mouth region, segmented into digit-level clips, and converted into a $200\times160$ event sequence. The same conversion pipeline is applied to FOMM, FaceFusion, and Face2Face, and the resulting event sequences are directly evaluated by the frozen ELMA encoder.

We randomly construct five attacker--victim pairs for the deepfake evaluation and keep the selected pairs fixed across all methods. Each generator produces 100 probes per pair. Every probe is compared only with the claimed victim's frozen three-sample enrollment template.

\begin{table}[t]
\centering
\caption{Deepfake attacks against frozen ELMA.}
\label{tab:deepfake_attack}
\small
\setlength{\tabcolsep}{2.8pt}
\renewcommand{\arraystretch}{1.08}
\begin{tabular}{@{}llrrrr@{}}
\toprule
\multirow{2}{*}{Method} & \multirow{2}{*}{Type} &
\multirow{2}{*}{$n$} & \multirow{2}{*}{\shortstack{Mean\\score}} &
\multicolumn{2}{c}{ASR} \\
\cmidrule(lr){5-6}
& & & & $\tau_{\mathrm{EER}}$ & $\tau_{\mathrm{FAR1}}$ \\
\midrule
FOMM & Motion & 500 & 0.5943 & 0.00\% & 0.00\% \\
FaceFusion & Swap & 500 & 0.5948 & 0.00\% & 0.00\% \\
Face2Face & Reenact. & 500 & 0.5974 & 0.00\% & 0.00\% \\
\bottomrule
\end{tabular}
\end{table}

None of the 1,500 generated probes is accepted at either threshold (Table~\ref{tab:deepfake_attack}). Mean scores lie between 0.5943 and 0.5974, and the outcome holds for all five attacker--victim pairs, whose per-pair mean scores range from 0.5045 to 0.6526. In this setting, transferred appearance or facial motion alone does not yield an accepted probe.

\paragraph{Physical replay attacks}
The attacker replays a recorded RGB video of an enrolled user on a physical display in front of the event camera. The benchmark contains 500 replay probes from identities 41--45, with 100 probes per identity. A DELL U2424H monitor operates at an active signal mode of $1920\times1080$ at 120~Hz, using 8-bit RGB SDR output without variable refresh rate and connected to an NVIDIA T400 4GB GPU. The 120-Hz refresh mode reduces display-side temporal undersampling and keeps the replay as faithful as possible to the original lip motion. Each replay probe is compared with the gallery of the same identity.

\begin{table}[t]
\centering
\caption{Physical replay against frozen ELMA (120-Hz display).}
\label{tab:replay_attack}
\small
\setlength{\tabcolsep}{4.0pt}
\renewcommand{\arraystretch}{1.08}
\begin{tabular}{@{}lrrrr@{}}
\toprule
\multirow{2}{*}{ID} & \multirow{2}{*}{$n$} &
\multirow{2}{*}{Mean score} & \multicolumn{2}{c}{ASR} \\
\cmidrule(lr){4-5}
& & & $\tau_{\mathrm{EER}}$ & $\tau_{\mathrm{FAR1}}$ \\
\midrule
41 & 100 & 0.7910 & 4.00\% & 0.00\% \\
42 & 100 & 0.5556 & 0.00\% & 0.00\% \\
43 & 100 & 0.4812 & 0.00\% & 0.00\% \\
44 & 100 & 0.4322 & 0.00\% & 0.00\% \\
45 & 100 & 0.6650 & 0.00\% & 0.00\% \\
\midrule
\textbf{Overall} & 500 & 0.5850 & \textbf{0.80\%} & \textbf{0.00\%} \\
\bottomrule
\end{tabular}
\end{table}

Physical replay leaves a small residual failure set: four of 500 probes are accepted at $\tau_{\mathrm{EER}}$ (0.8\% ASR), and none at $\tau_{\mathrm{FAR1}}$ (Table~\ref{tab:replay_attack}). All four belong to ID~41, with scores of 0.833110, 0.832871, 0.835534, and 0.835008, each just above $\tau_{\mathrm{EER}}=0.832385$. No probe from IDs~42--45 crosses either threshold, so replay poses a limited but non-zero risk under the tested setting.

Across the three attacks, zero-effort impersonation has the highest ASR, no deepfake probe is accepted, and replay causes only four near-boundary acceptances. Zero-effort and replay failures concentrate in particular identities, so vulnerability is identity-dependent rather than uniform across users. The residual replay acceptances motivate EPC-PAD.

\subsection{Replay Detection with EPC-PAD}
\label{subsec:epcpad_eval}

At the independently calibrated threshold, EPC-PAD rejects all replay probes at a cost of 5.2 points of genuine TAR; a lower threshold removes ELMA's residual replay failures with no TAR loss on the jointly evaluated subset. Display-based replay imposes periodic brightness modulation through the screen refresh process, and an event camera recapturing the display records this temporal structure directly. We first analyze the phase structure of replayed events, then evaluate the fixed EPC-PAD descriptor under the ELMA verification protocol and examine its threshold sensitivity.

\paragraph{Phase structure of replay}
\label{para:phase_replay}
We compare 100 bona fide and 100 replay samples without changing ELMA. ON- and OFF-polarity events are accumulated on a common 1-ms grid. At 120~Hz, the relative ON/OFF phase is computed from the full-recording Fourier coefficients, while polarity-specific phase-locking values (PLVs) use 0.5-s windows with a 0.25-s stride. This separates the phase relation between polarities from the consistency of each polarity over time. We also compute the 120-Hz power spectral density (PSD) ratio.

\begin{figure}[!t]
    \centering
    \includegraphics[width=0.8\columnwidth]{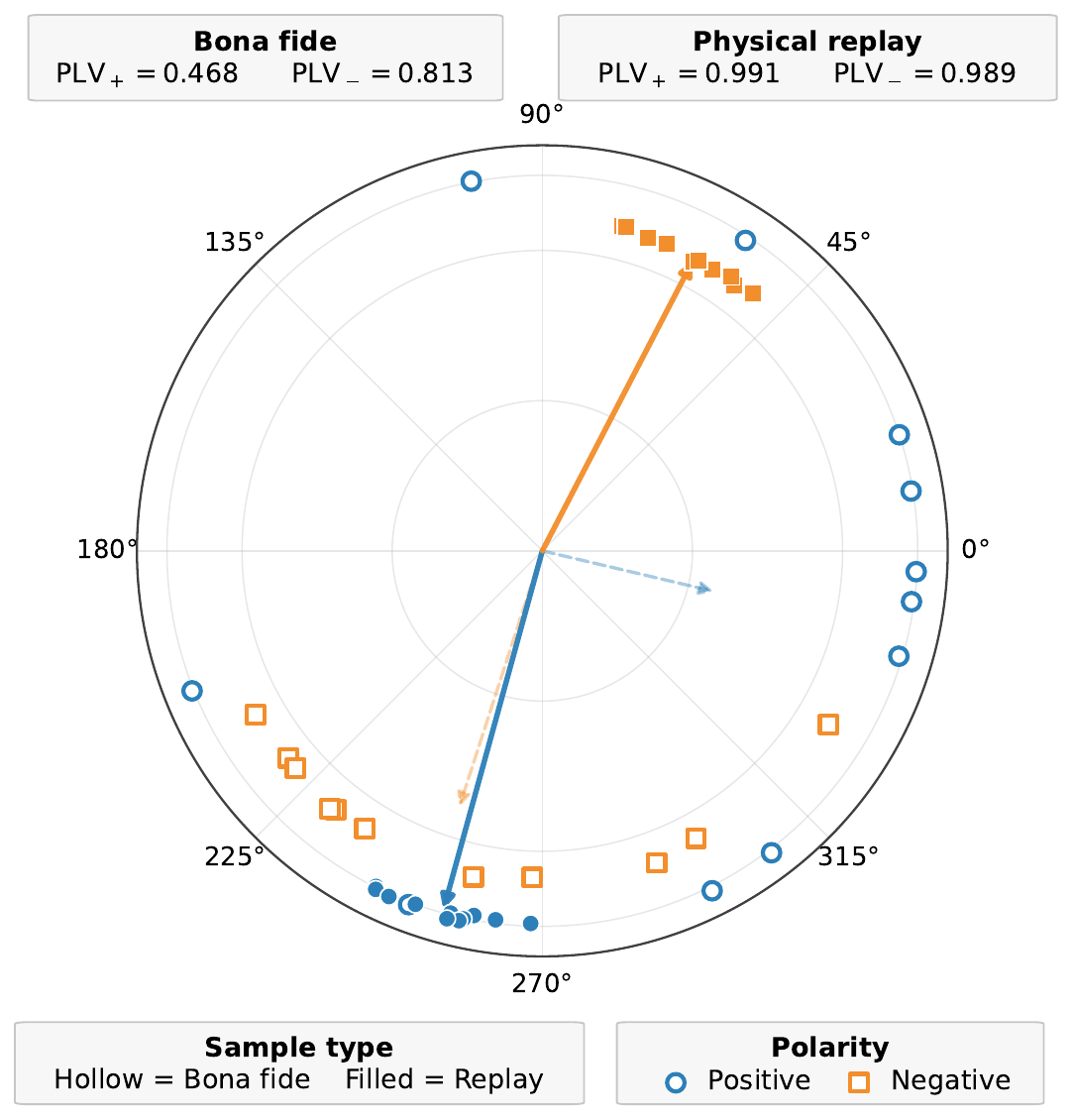}
    \caption{Representative 120-Hz window-level phase distributions for bona fide and physical-replay recordings. Circles and squares denote positive and negative polarities, respectively; hollow markers denote bona fide windows and filled markers denote replay windows. Arrows indicate the mean phase direction for each polarity, and the corresponding PLVs are reported above the plot.}
    \label{fig:epcpad_phase_locking}
\end{figure}

Figure~\ref{fig:epcpad_phase_locking} shows representative examples: bona fide phases are relatively dispersed (PLV$_+=0.468$, PLV$_-=0.813$), whereas replay phases form two compact, approximately opposite clusters (PLV$_+=0.991$, PLV$_-=0.989$). Across all recordings, replay has a mean ON/OFF phase cosine of $-0.988$, compared with $-0.077$ for bona fide, and the mean positive/negative PLVs increase from 0.373/0.388 to 0.993/0.992. The 120-Hz PSD ratio also rises from 0.006 to 0.012.

\paragraph{EPC-PAD calibration and joint evaluation}
We apply the EPC-PAD descriptor defined in Sec.~\ref{sec:method}, retaining the enrollment templates, verification split, and frozen ELMA thresholds from Sec.~\ref{subsec:security_eval}. EPC-PAD is calibrated separately on the bona fide calibration subset from IDs~31--40, comprising 10 identities, 10 digits per identity, and two calibration samples per digit, for a total of 200 samples. The first percentile of their replay-prototype distances is the fixed PAD threshold, $\tau_P=0.816746$, frozen before evaluation. Standalone PAD evaluation uses 500 bona fide samples from identities 41--50 and the original 500 replay probes from identities 41--45.

At this threshold, EPC-PAD rejects all 500 replay probes and 22 of the 500 bona fide probes, yielding 0\% APCER, 4.4\% BPCER, and 2.2\% ACER. The four replay probes previously accepted by ELMA have replay-prototype distances of 0.358316, 0.161719, 0.049767, and 0.124672, all below $\tau_P$, so EPC-PAD rejects every replay failure of the frozen ELMA.

\begin{table}[t]
\centering
\caption{Joint ELMA and EPC-PAD evaluation at $\tau_P=0.816746$. Replay ASR: 500 probes; genuine TAR: 250-probe subset.}
\label{tab:joint_system}
\small
\setlength{\tabcolsep}{3.0pt}
\renewcommand{\arraystretch}{1.08}
\begin{tabular}{@{}lrrrr@{}}
\toprule
& \multicolumn{2}{c}{Replay ASR} & \multicolumn{2}{c}{Genuine TAR} \\
\cmidrule(lr){2-3}\cmidrule(lr){4-5}
System & $\tau_{\mathrm{EER}}$ & $\tau_{\mathrm{FAR1}}$
       & $\tau_{\mathrm{EER}}$ & $\tau_{\mathrm{FAR1}}$ \\
\midrule
ELMA & 0.80\% & 0.00\% & 99.60\% & 96.00\% \\
ELMA+EPC-PAD & \textbf{0.00\%} & \textbf{0.00\%} & 94.40\% & 90.80\% \\
\bottomrule
\end{tabular}
\end{table}

The joint system accepts a probe only when both ELMA and EPC-PAD accept it. Table~\ref{tab:joint_system} evaluates the same 250 bona fide probes from identities 41--45 with both modules. ELMA alone accepts 249/250 probes at $\tau_{\mathrm{EER}}$ and 240/250 at $\tau_{\mathrm{FAR1}}$, and EPC-PAD adds 13 genuine rejections at each operating point. At $\tau_{\mathrm{EER}}$, replay ASR therefore falls from 0.8\% to 0\% while genuine TAR falls from 99.6\% to 94.4\%; at $\tau_{\mathrm{FAR1}}$, replay ASR stays at 0\% and TAR falls from 96.0\% to 90.8\%. The 5.2-point TAR cost is the same at both thresholds, but at $\tau_{\mathrm{FAR1}}$ ELMA already rejects all tested replay probes, so the detector adds security only at $\tau_{\mathrm{EER}}$.

\paragraph{Threshold sensitivity and security--usability trade-off}
We vary the PAD threshold $\tau_P$ with ELMA and its identity thresholds fixed. The sweep includes the decision boundaries induced by the 500 bona fide and 500 replay distances, together with a regular grid from 0 to 1.

\begin{figure}[!t]
    \centering
    \includegraphics[width=0.8\columnwidth]{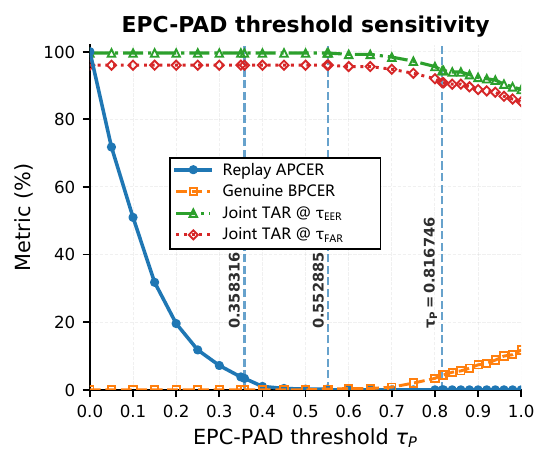}
    \caption{EPC-PAD threshold sensitivity. Standalone APCER and BPCER use 500 replay and 500 bona fide samples, respectively. Joint TAR is evaluated on the same 250 bona fide probes at the fixed ELMA thresholds $\tau_{\mathrm{EER}}$ and $\tau_{\mathrm{FAR1}}$. Dashed lines mark the attack-oriented boundary at 0.358316, the upper replay-distance boundary at 0.552885, and the independently calibrated PAD threshold $\tau_P=0.816746$.}
    \label{fig:epcpad_threshold_sensitivity}
\end{figure}

Figure~\ref{fig:epcpad_threshold_sensitivity} shows that once $\tau_P$ exceeds 0.358316, all replay probes that previously passed ELMA are rejected. At 0.552885, all 500 replay probes are rejected while only one of the 500 bona fide samples is rejected (0.2\% BPCER), and joint TAR remains 99.6\% and 96.0\% at $\tau_{\mathrm{EER}}$ and $\tau_{\mathrm{FAR1}}$, respectively. At the independently calibrated $\tau_P=0.816746$, APCER remains 0\%, BPCER rises to 4.4\%, and joint TAR decreases to 94.4\% and 90.8\%.

Any threshold above 0.358316 removes ELMA's residual replay failures, and 0.552885 separates all tested replay probes at almost no cost in genuine acceptance. The calibrated $\tau_P=0.816746$ is more conservative and rejects more genuine users without additional replay rejection on this benchmark. Replay rejection thus saturates at a low threshold, and raising $\tau_P$ further mainly increases false rejection of bona fide users (11.8\% BPCER and 88.8\%/85.2\% TAR at $\tau_P=1.0$). The formal result remains the one obtained with the independently calibrated threshold.
\section{Conclusion and Future Work}
\label{sec:conclusion}

This paper studies event-based lip-motion verification under limited enrollment, changing acquisition conditions, and presentation attacks. We propose ELMA, which combines multi-rate temporal encoding, temporal-slot pooling, and identity-discriminative learning for enrollment-based verification, together with EPC-PAD for replay detection from event-domain phase cues. Experiments on DVSpeaker show strong performance under matched conditions and substantial gains over baselines under viewpoint and illumination mismatch, while large viewpoint shifts remain challenging. Cross-dataset evaluation on DVSLip and OuluVS2 further demonstrates both the reuse potential and the limits of the learned representation. Security experiments show that identity matching alone does not guarantee presentation authenticity, and EPC-PAD provides complementary protection against physical replay.

Future work will focus on view-invariant lip-motion modeling, more unconstrained speaking and acquisition conditions, and replay evaluation across different displays and refresh rates.

\balance
\bibliographystyle{IEEEtran}
\bibliography{references}

\end{document}